\documentclass[letterpaper]{article}
\usepackage{aaai2027}
\usepackage[hyphens]{url}
\usepackage{graphicx}
\usepackage{natbib}
\usepackage{caption}
\usepackage{amsmath}
\usepackage{amssymb}
\usepackage{graphicx}
\usepackage{booktabs}
\usepackage{array}
\usepackage{tabularx}
\usepackage{microtype}

\title{RallyTT: A Motion-Capture Dataset with Benchmarks for Multi-Skill Control and Interaction Modeling in Humanoid Table Tennis}
\author{
    Qilin Wang,
    Ziteng Feng,
    Yuming Chen,
    Yinghao Huang\thanks{Email: yinghaohuang91@gmail.com}\corresponding
}
\affiliations{
    Great Bay University
}

\begin{document}

\begingroup
\makeatletter
\let\originaltitlefnsymbol\@fnsymbol
\renewcommand{\@fnsymbol}[1]{\ifcase#1\or *\or \textdagger\else\originaltitlefnsymbol{#1}\fi}
\maketitle
\makeatother
\endgroup

\begin{abstract}
Table tennis is a challenging testbed for embodied intelligence,
requiring precise racket control, rapid responses to fast ball
dynamics, diverse stroke execution, and opponent-aware decision-
making. These capabilities require high-quality motion capture data.
However, existing datasets mainly target visual perception or
partial-body sensing and lack the high-frequency full-body kinematics
needed for physics-based humanoid control.

To address this limitation, we introduce RallyTT, a full-body table-tennis motion capture dataset, containing 1,513 sequences and over 2 million frames collected at 240~Hz from eight skilled players using Xsens IMU suits. Its single-player subset covers 17 fine-grained stroke skills, while its paired-interaction subset captures realistic rallies, including counter-drive, counter-smash and rallies. 

We establish two benchmark tasks based on RallyTT. The multi-skill control benchmark trains a skill-conditioned humanoid controller to execute stable ball returns across all 17 skills. For the interaction benchmark, we train a cross-attention CVAE on paired rally motions to predict a player's body motion conditioned on the opponent's motion history.

Experiments show that RallyTT can effectively increase return counts in both single-skill and multi-skill control. For example, Forehand Slice improves by 58\% on the single-skill benchmark, while adaptive multi-skill performance improves by 91\%. Results on the interaction benchmark further show that paired rally data supports effective opponent-conditioned response prediction. Together, these findings establish RallyTT as a valuable resource for physically grounded sports control and interaction-aware embodied intelligence.

\end{abstract}

\begin{links}
\link{Project}{https://wangqilin570.github.io/RallyTT-website/}
\end{links}

\section{Introduction}

Embodied intelligence requires agents not only to perceive and reason about the world, but also to execute physically precise actions in dynamic environments. Recent progress in embodied AI has advanced high-level perception, language-conditioned planning, and general robot policies~\cite{rt2,openxembodiment,openvla,pi0}. However, fine-grained motor skill acquisition remains a major bottleneck, especially for contact-rich tasks that require accurate timing, whole-body coordination, and interaction with other agents. Without high-quality motion data and control-oriented benchmarks, an agent may infer what action should be taken, but still fail to perform the action with the physical precision required by real-world contact-rich embodied manipulation tasks such as table tennis.

\begin{figure}[t]
\centering
\includegraphics[width=\columnwidth]{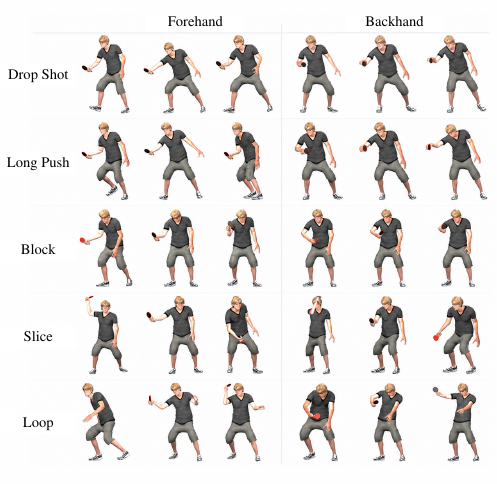}
\caption{Rendered RallyTT motion samples across representative table-tennis stroke skills. }
\label{fig:rallytt_motion_samples}
\end{figure}

Table tennis is a representative example of this challenge. Unlike standard locomotion tasks, where the main objective is often to maintain balance and move toward a target, table tennis requires an agent to coordinate full-body motion with a fast-moving ball, control racket pose within a short contact window, and recover quickly for the next exchange. A small error in racket angle, wrist motion, body timing, or contact position can dramatically change the returned ball or lead to a complete miss. Therefore, table-tennis control is not merely a problem of moving a humanoid body, but also a problem of learning fine-grained, contact-sensitive, and strategy-dependent motor skills.

This difficulty becomes more evident when considering the diversity of table-tennis techniques. Competitive players do not return the ball with one generic hitting motion. Instead, they choose among short pushes, long pushes, drives, blocks, smashes, loops, and other stroke types according to ball speed, incoming direction, opponent position, and tactical intention. These skills differ in racket orientation, swing trajectory, force generation, body posture, and recovery behavior. For example, a short push requires compact motion and precise placement near the table, while a smash requires strong acceleration and aggressive forward body transfer. A loop involves a different upward-forward swing pattern from a flat drive. Such distinctions are essential for competitive table tennis, but they are difficult to learn without high-quality motion data that explicitly captures fine-grained stroke categories.

Existing motion datasets are insufficient for this purpose. General human motion datasets, such as CMU MoCap and AMASS, provide large-scale full-body motions and have been widely used for motion synthesis and physics-based character control~\cite{cmumocap,amass}. However, they are not designed for high-speed racket sports and usually lack table-tennis-specific contact details. Video-based table-tennis datasets are valuable for perception, pose reconstruction, and visual analysis~\cite{spin,tt3d}. Nevertheless, visual reconstruction may suffer from occlusion, motion blur, temporal noise, and inaccurate hand or racket estimation. These errors are especially harmful for physics-based control, where small deviations in racket pose or contact timing can destabilize a learned controller. Sensor-based table-tennis datasets capture useful racket, swing, or training signals~\cite{ttswing,t3set}, but many of them focus on partial-body measurements or coaching analysis rather than synchronized full-body kinematics. As a result, existing datasets cannot fully support skill-diverse, full-body, racket-aware table-tennis control.

Another limitation is the lack of interaction modeling. Table tennis is inherently adversarial and interactive: a player's next motion depends not only on the ball, but also on the opponent's position, stroke style, timing, and likely intention. Paired interaction data such as Inter-X~\cite{interx} and actor-conditioned reaction synthesis such as ReGenNet~\cite{regennet} provide foundations for modeling responses to another person's motion. However, many existing control settings formulate table tennis as a single-agent ball-return problem, where the agent observes an incoming ball and tries to return it successfully. Real rallies require opponent-dependent responses, offensive--defensive transitions, and preparation for future exchanges. A useful table-tennis dataset should therefore support both isolated skill learning and two-player interaction modeling.

To address these limitations, we introduce RallyTT, a full-body motion-capture dataset and benchmark for skill-diverse interactive table tennis. Figure~\ref{fig:rallytt_motion_samples} shows representative RallyTT sample motions across several table-tennis stroke skills. RallyTT is collected from eight skilled table-tennis players using a high-frequency motion-capture system at 240~Hz. The dataset consists of two complementary parts. The first part contains 17 isolated stroke skills, covering both forehand and backhand techniques across offensive and defensive playstyles. These single-player skill demonstrations provide a rich motion foundation for learning skill-conditioned policies and stroke-specific motion priors. The second part contains four categories of two-player interaction sequences, capturing rally motions, attack-defense transitions, recovery steps, and opponent-conditioned responses. Together, these two parts make RallyTT suitable for both low-level motor control and high-level interaction modeling.

Based on RallyTT, we establish two benchmark tasks. The first task evaluates skill-conditioned humanoid table-tennis control. Using the isolated stroke subset, we train a physics-based humanoid policy that can execute all 17 stroke skills and return incoming balls to the opponent's side. This task evaluates whether a dataset can support stable, fine-grained, and multi-skill table-tennis control. The second task evaluates opponent-conditioned response prediction. Using the two-player rally subset, we train a cross-attention CVAE prior that models short-term response dynamics from paired player motion histories. This task evaluates whether the dataset can support interaction-aware motion prediction and rally-level behavior modeling. Importantly, these two benchmarks evaluate complementary properties of motion
data, thereby linking motion-capture quality to both low-level humanoid control and high-level interactive behavior modeling.

Our experiments show that RallyTT provides clear benefits for embodied table-tennis learning. Policies trained on RallyTT achieve stable ball returns across a broader set of skills than previous table-tennis control settings. Compared with representative baselines, the RallyTT-based policy improves skill coverage, long-horizon return stability, and landing accuracy. The interaction-prior benchmark further shows that the two-player subset provides a challenging setting for modeling opponent-conditioned response dynamics. These results suggest that RallyTT is not merely a motion collection, but a control-oriented dataset and benchmark for studying skill-diverse and interaction-aware table-tennis agents.

The main contributions of this work are:
\begin{itemize}
    \item We introduce RallyTT, a high-frequency, full-body,
    racket-aware motion-capture dataset. To the best of our knowledge, RallyTT provides
    the broadest skill coverage among existing table-tennis
    motion-capture datasets, covering 17 fine-grained stroke skills,
    and is the first to include synchronized paired full-body motions
    from competitive two-player rallies.

    \item We establish two benchmark tasks on RallyTT:
    physics-based multi-skill humanoid control and
    opponent-conditioned interaction modeling. Experiments validate
    RallyTT through both tasks, showing that it supports stable
    multi-skill control and provides a challenging benchmark for
    interaction-aware motion prediction.

    \item By unifying fine-grained isolated stroke demonstrations with synchronized paired rally motions, RallyTT bridges isolated skill acquisition and dyadic interaction modeling within a single dataset, enabling the unified study of skill-conditioned and opponent-aware motion behaviors.
\end{itemize}

\section{Related Work}

\subsection{Motion Capture Methods}

Human motion can be captured through camera-based, inertial, and task-specific sensing paradigms. \textit{Camera-based motion capture} includes optical marker-based systems and markerless reconstruction. Optical marker-based systems use calibrated cameras and body markers to recover accurate 3D motion~\cite{pose_review}, but they usually require controlled capture spaces and post-processing; for example, SOMA automatically labels marker point clouds and solves them into body motion~\cite{soma}. Markerless vision methods estimate 3D pose or body shape from images or videos, ranging from temporally optimized mesh recovery to real-time skeletal pose estimation~\cite{markerless_shape_time,vnect}. However, video-based reconstruction remains sensitive to motion blur, self-occlusion, temporal inconsistency, and inaccurate hand or racket estimation, which are especially harmful for physics-based control. \textit{Wearable inertial motion capture} reconstructs body motion from body-mounted IMUs. Commercial systems such as Xsens MVN use multiple miniature inertial sensors for full-body tracking~\cite{xsens_mvn}, while recent sparse-IMU methods such as DIP and PIP further reduce the number of sensors needed for real-time full-body pose estimation~\cite{dip,pip}. Since inertial capture is less dependent on camera visibility, it is well suited for high-speed and occlusion-heavy sports motions. Finally, \textit{task-specific wearable or object-mounted sensing} captures domain signals such as racket kinematics, swing patterns, or contact events. Prior table-tennis sensing systems use wrist-worn audio-IMU fusion for shot detection or racket-mounted IMUs for forehand stroke evaluation~\cite{wearable_shot_detection,tt_imu_forehand}. These systems are valuable for performance analysis, but often emphasize partial-body, equipment-level, or event-level signals rather than synchronized full-body kinematics. RallyTT adopts full-body IMU capture to provide high-frequency table-tennis motions for humanoid control and paired rally interaction modeling.

\subsection{Humanoid Control and Motion Priors}

Physics-based humanoid control combines reinforcement learning, imitation, motion priors, hierarchical control, and distillation. Representative methods include trajectory optimization and sampling-based control~\cite{mordatch2012,liu2016}, DeepMimic-style motion imitation~\cite{deepmimic}, adversarial motion priors such as AMP~\cite{amp}, reusable skill embeddings and conditional priors such as ASE, CALM, C-ASE, PULSE, and PHC~\cite{ase,calm,case,pulse,phc}, as well as mixture-of-experts, residual control, and distillation-based approaches for scalable skill learning~\cite{mcp,moecontrol,residualrl,distillationcontrol}. However, their effectiveness depends heavily on the availability of high-quality task-specific motion data. Table tennis requires precise racket pose, short-window contact timing, whole-body coordination, and clear distinctions among strokes such as push, block, flick, loop, drive, and smash. Without skill-granular racket-aware demonstrations, motion-prior methods may fail to preserve these subtle but critical differences. RallyTT addresses this data gap by providing high-frequency,
skill-granular, racket-aware demonstrations that can be combined with
imitation-based and motion-prior-based controllers to preserve
technique-specific whole-body coordination while optimizing task
objectives such as stable ball returns and accurate ball placement.

\subsection{Sports Control and Interaction Modeling}

Table tennis has long been studied as a challenging domain for sports control, including model-based trajectory planning, dynamic movement primitives, imitation learning, and reinforcement learning~\cite{andersson1988,muelling2013,kober2014}. Recent systems further demonstrate strong ball-return performance in robotic or simulated settings, including high-speed table-tennis robot systems, DeepMind's robot table-tennis player, HITTER, SMASH, PACE, Physical PingPong, and broader sports-control benchmarks such as SMPLOlympics~\cite{sonytabletennis,omrontabletennis,deepmind_tabletennis,hitter,smash,pace,physicalpingpong,smplolympics}. Beyond table tennis, SkillMimic learns diverse basketball interaction skills with a unified imitation reward~\cite{skillmimic}. Human--human interaction research includes Inter-X's paired motion dataset~\cite{interx} and ReGenNet's actor-conditioned reaction synthesis~\cite{regennet}. These studies motivate complementary goals: acquiring diverse sports skills and predicting responses to another player. Existing table-tennis systems primarily emphasize ball return, leaving fine-grained stroke diversity and opponent-conditioned response modeling less explored. RallyTT complements these efforts with a full-body stroke library and paired rally demonstrations for multi-skill control and interaction modeling.

\section{RallyTT Dataset}
\label{sec:rallytt}

\subsection{Data Collection}

\begin{figure*}[!t]
    \centering
    \includegraphics[
        width=0.92\textwidth,
        keepaspectratio
    ]{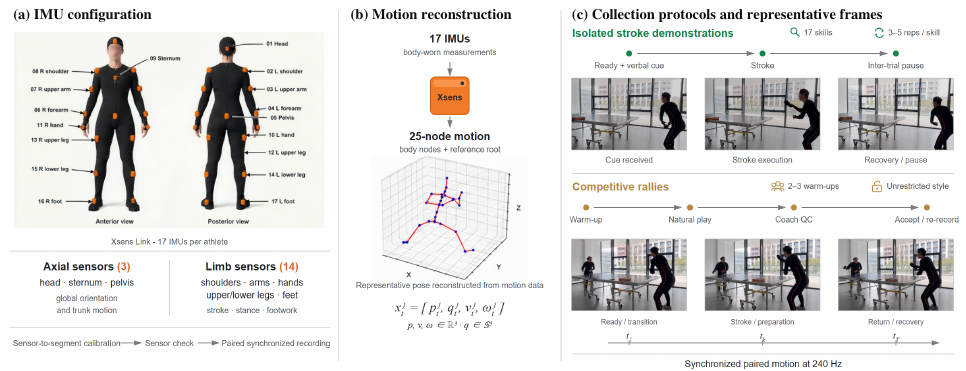}
    \caption{
    RallyTT data acquisition and processing.
    (a) Configuration of 17 body-worn IMUs.
    (b) Reconstruction of the 25-node motion representation.
    (c) Collection protocols and representative frames for isolated stroke
    demonstrations and synchronized competitive rallies.
    }
    \label{fig:rallytt_capture_setup}
\end{figure*}

We introduce RallyTT, a full-body motion-capture dataset for
control-oriented humanoid table tennis. RallyTT uses an Xsens MVN
inertial system, avoiding video-based occlusion, motion blur, and
inaccurate hand or racket reconstruction. As shown in
Figure~\ref{fig:rallytt_capture_setup}(a), its 17 body-worn IMUs span
three axial and 14 limb segments to capture trunk motion, strokes,
stance, and footwork. Each session begins with sensor-to-segment
calibration and checks, followed by synchronized recording at 240~Hz.

The reconstruction process is illustrated in
Figure~\ref{fig:rallytt_capture_setup}(b). The Xsens MVN recordings
are exported as FBX skeleton animations at 240~Hz. Each animation
contains 25 nodes, comprising 23 body segments, a reference root,
and an attached racket prop. The FBX files encode frame-wise local
translations and rotations. During preprocessing, these local
transforms are converted into global positions
\(\mathbf{p}_{i}^{t}\) and quaternion orientations
\(\mathbf{q}_{i}^{t}\) through the kinematic hierarchy, while the
linear and angular velocities, \(\mathbf{v}_{i}^{t}\) and
\(\boldsymbol{\omega}_{i}^{t}\), are derived from consecutive poses.
Accordingly, the state of node \(i\) at frame \(t\) is represented as
\begin{equation}
\mathbf{x}_{i}^{t} =
\left[
\mathbf{p}_{i}^{t},
\mathbf{q}_{i}^{t},
\mathbf{v}_{i}^{t},
\boldsymbol{\omega}_{i}^{t}
\right].
\label{eq:node_state}
\end{equation}
Here, \(\mathbf{p}_{i}^{t},\mathbf{v}_{i}^{t},
\boldsymbol{\omega}_{i}^{t}\in\mathbb{R}^{3}\), while
\(\mathbf{q}_{i}^{t}\in\mathbb{S}^{3}\) denotes a unit quaternion.
This representation preserves full-body coordination and
racket-related motion information required for motion imitation and
physics-based humanoid control.

RallyTT comprises recordings from eight skilled table-tennis players and
coaches aged from 14 to 52 years, including both male and female
participants. The participants exhibited diverse stroke techniques,
footwork patterns, grips, and playing preferences. As illustrated in
Figure~\ref{fig:rallytt_capture_setup}(c), the isolated-stroke protocol
begins with a ready posture and verbal skill cue, followed by stroke
execution and an inter-trial pause. Each skill is repeated three to
five times per participant. For competitive
interactions, players first complete two to three warm-up rallies and
then play in their natural styles without prescribed stroke
sequences. The captured sequences are checked for motion
quality, and unsuccessful or corrupted trials are recorded again.
Ball-free synchronized shadow rallies are additionally collected as a
separate interaction category.

\subsection{Dataset Composition}

\begin{figure}[!t]
    \centering
    \includegraphics[width=\columnwidth]{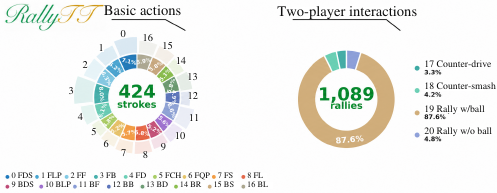}
    \caption{Composition of the RallyTT dataset. Left: distribution of the
    single-player subset across 17 fundamental stroke categories. Right:
    distribution of the two-player subset across four interaction categories.
    }
    \label{fig:rallytt_composition}
\end{figure}

RallyTT contains two complementary subsets: a single-player skill subset and a two-player interaction subset. The overall composition and category distribution of these two subsets are summarized in Fig.~\ref{fig:rallytt_composition}.

The single-player subset covers 9 forehand and 8 backhand stroke skills
across offensive and defensive playstyles, providing skill-granular
demonstrations for motion-prior learning and multi-skill control. The
two-player subset contains four interaction categories: counter-drive,
counter-smash, rally with ball, and rally without ball. These paired
motions capture continuous exchanges, skill transitions, recovery
steps, and opponent-conditioned responses, supporting interaction-prior
learning and response prediction. Detailed dataset statistics, usage of the
single-player and two-player subsets, and the corresponding training
and evaluation partitions are provided in the supplementary material.

\subsection{Comparison with Existing Datasets}

\begin{table}[t]
\centering
\scriptsize
\setlength{\tabcolsep}{1.3pt}
\begin{tabular*}{\columnwidth}{@{\extracolsep{\fill}} c c c c c c}
\toprule
\textbf{Dataset} & \textbf{Domain} & \textbf{Capture} & \textbf{Full-body} & \textbf{Interaction} & \textbf{Skills} \\
\midrule
CMU & General & Optical & Yes & Limited & N/A \\
AMASS & General & MoCap collection & Yes & Limited & N/A \\
SPIN & Table tennis & Video & Estimated & Limited & Limited \\
TT3D & Table tennis & Video recon. & Estimated & Limited & Limited \\
TT4D & Table tennis & Video recon. & Estimated & Limited & Visual-focused \\
TTSwing & Table tennis & Sensor & No & No & Swing-focused \\
T3Set & Table tennis & Multimodal & Partial & Limited & Training-focused \\
TTMD6 & Table tennis & MoCap & Partial & Limited & 6 \\
\textbf{RallyTT} & Table tennis & IMU MoCap & \textbf{Yes} & \textbf{Yes} & \textbf{17} \\
\bottomrule
\end{tabular*}
\caption{Comparison of datasets related to human motion, table-tennis analysis, and physics-based control.}
\label{tab:dataset_comparison}
\end{table}

Table~\ref{tab:dataset_comparison} compares RallyTT with representative datasets. General motion-capture datasets such as CMU MoCap and AMASS~\cite{cmumocap,amass} provide valuable full-body human motion, but they are not designed for high-speed racket sports and do not contain fine-grained table-tennis stroke demonstrations. Video-based table-tennis datasets such as SPIN, TT3D, and TT4D~\cite{spin,tt3d,tt4d} provide useful visual observations and reconstructed motion for perception and sports analysis, but their motion quality can be affected by occlusion, motion blur, temporal noise, and inaccurate hand or racket estimation. These artifacts are especially problematic for physics-based controller training, where small deviations in racket pose or contact timing can destabilize the policy.

Sensor-based table-tennis datasets such as TTSwing and T3Set~\cite{ttswing,t3set} capture useful racket, swing, or training signals, but they usually focus on partial-body measurements, coaching analysis, or swing recognition rather than synchronized full-body humanoid control. Existing table-tennis MoCap datasets such as TTMD6~\cite{ttmd6} are closer to our setting, but they contain fewer stroke categories and limited rally-style interaction. In contrast, RallyTT is designed specifically for control-oriented learning. It provides high-frequency full-body kinematics, racket-aware motion, a 17-skill stroke repertoire, and paired two-player rally sequences.

These properties make RallyTT suitable for two complementary benchmark directions. First, the single-player stroke subset supports large-scale skill acquisition, motion-prior learning, and skill-conditioned physics-based control. Second, the two-player interaction subset provides interaction-rich demonstrations for studying skill transitions, attack-defense patterns, opponent-conditioned response prediction, and strategy-aware table-tennis behavior.

\section{Multi-Skill Control}
\label{sec:ppp}

To evaluate whether RallyTT can support physics-based humanoid table-tennis control, we define a multi-skill control benchmark based on the 17 single-player stroke skills in RallyTT. The goal is to train a simulated humanoid to execute a designated stroke and return the incoming ball to the opponent's side. This task evaluates both motion imitation and task-level control: the policy must preserve the motion characteristics of different stroke skills while maintaining balance, contacting the ball, and producing stable returns. We instantiate this benchmark using a Physical PingPong-style training pipeline~\cite{physicalpingpong}.

\subsection{Three-Stage Control Pipeline} 
\begin{figure*}[!t] \centering \includegraphics[width=0.92\textwidth]{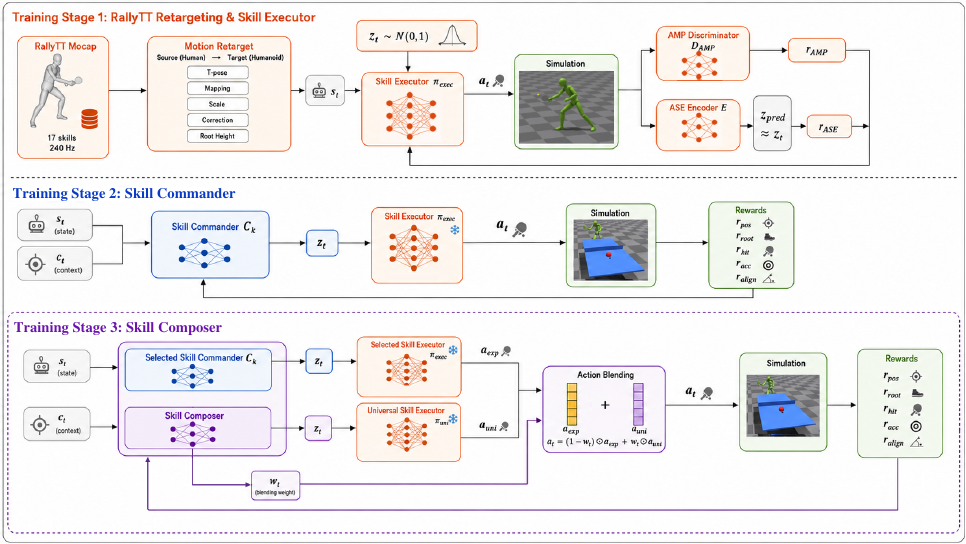} \caption{Three-stage multi-skill control pipeline for RallyTT.} \label{fig:control_pipeline} \end{figure*}

Figure~\ref{fig:control_pipeline} summarizes the three-stage control pipeline. First, we train skill-specific latent-conditioned \textit{Skill Executors} from retargeted RallyTT stroke demonstrations. For each stroke skill $k$, the executor takes the humanoid state $s_t$ and a sampled latent style code $z_t$ as input and outputs the humanoid action:
\begin{equation}
a_t = \pi_{\mathrm{exec}}^{k}(s_t, z_t).
\end{equation}
Each skill-specific executor is pretrained with AMP and ASE objectives to match its retargeted motion distribution while preserving latent predictability, producing a library of 17 skill-specific executors.
In addition, a Universal Skill Executor is trained on the union of all 17 retargeted stroke demonstrations.

Second, we freeze the Skill Executors and train skill-specific \textit{Skill Commanders}. For each stroke skill $k$, a commander $C_k$ observes the humanoid state $s_t$ and task context $c_t$, including ball trajectory, target landing region, and desired body placement, and predicts a latent command:

\begin{equation}
\mathbf{a}^{k}_t=\pi_{\mathrm{exec}}^{k}(\mathbf{s}_t,\operatorname{norm}(C_k(\mathbf{s}_t,\mathbf{c}_t))).
\end{equation}
The commander is optimized with PPO using task rewards for racket-ball approach, valid contact, landing accuracy, root positioning, and racket orientation, together with an AMP-style regularization term to preserve natural motion during policy learning.

Third, we train a \textit{Skill Composer} for unified multi-skill control. The pretrained skill commanders and executors are kept frozen as expert branches. Given the current state, task context, and skill command $k$, the selected expert produces
\begin{equation}
a_{\mathrm{exp}}^{k}
=
\pi_{\mathrm{exec}}^{k}(s_t, \operatorname{norm}(C_k(s_t, c_t))).
\end{equation}
In parallel, the composer predicts a universal latent command and an action-level blending weight $w_t$. The universal latent is passed to a shared Universal Skill Executor to produce $a_{\mathrm{uni}}$. This executor is obtained by applying the Stage-1 executor training procedure to the union of all retargeted RallyTT stroke demonstrations, rather than to a single stroke category. The final action is computed by joint-level action blending:
\begin{equation}
a_t =
(1-w_t) \odot a_{\mathrm{exp}}^{k}
+
w_t \odot a_{\mathrm{uni}}.
\end{equation}
Only the Skill Composer is updated in this stage. This design preserves skill-specific stroke behavior while allowing shared corrections for balance, recovery, and long-horizon return stability across rallies.

\section{Interaction Prior}
\label{sec:interaction_prior}

Beyond single-agent ball return, RallyTT also enables interaction-aware motion modeling from paired rally sequences. We formulate opponent-conditioned response prediction as the second benchmark task. Given a short history of the controlled player and opponent motions, the model predicts a plausible future response motion for the controlled player after a short reaction delay. This task asks whether the dataset captures regularities such as preparation, recovery, attack-defense switching, and opponent-conditioned timing.

We use a cross-attention-conditioned conditional variational autoencoder (CVAE) as the interaction prior. Let $x_{t-H:t}^{A}$ and $x_{t-H:t}^{B}$ denote the recent motion histories of the controlled player and the opponent, where $H$ is the history length. The target response is the controlled player's future motion after a delay,
$y=x_{t+D:t+D+F}^{A}$, where $D$ is the delay and $F$ is the prediction horizon. Here, $E_A$ and $E_B$ denote frame-wise embedding functions for the controlled player and opponent, respectively; their outputs serve as queries and keys/values to infer an interaction context $h$:
\begin{equation}
h = \mathrm{CrossAttn}(E_A(x_{t-H:t}^{A}), E_B(x_{t-H:t}^{B})).
\end{equation}
A latent variable $z$ captures multimodal response choices. During training, the posterior encoder predicts $q_\phi(z|h,y)$ and the history-conditioned prior predicts $p_\theta(z|h)$. We sample $z_q \sim q_\phi(z|h,y)$ and decode the prior mean $\mu_p(h)$:
\begin{equation}
\hat{y}_q = D_\psi(h,z_q), \quad
\hat{y}_p = D_\psi(h,\mu_p(h)).
\end{equation}
The training objective combines posterior reconstruction, KL regularization, and an auxiliary prior reconstruction term:
\begin{equation}
\mathcal{L} =
\|\hat{y}_q-y\|_2^2
+ \beta D_{\mathrm{KL}}(q_\phi(z|h,y)\|p_\theta(z|h))
+ \lambda \|\hat{y}_p-y\|_2^2.
\end{equation}
At inference and evaluation, only the prior mean is used; the ground-truth future is not observed.

This interaction prior is intentionally separated from the PPP control benchmark. PPP evaluates whether isolated RallyTT strokes can train stable physics-based return policies. The interaction prior evaluates whether two-player RallyTT sequences contain useful statistical structure for predicting rally responses. Together, these tasks make RallyTT a dataset and benchmark rather than only a collection of captured motions.

\FloatBarrier
\section{Experiments}
\label{sec:experiments}

We organize the experiments around three questions. First, can RallyTT support physics-based humanoid table-tennis control across a broad stroke repertoire? Second, does the paired rally subset provide useful supervision for learning an opponent-conditioned interaction prior? Third, when training over 17 skills, does the policy preserve distinct stroke styles or collapse into a generic hitting motion?

\subsection{RallyTT for Multi-Skill Control}

We compare RallyTT with the motion dataset used by PhysicsPingPong
(PPP)~\cite{physicalpingpong} under identical controller, training,
incoming-ball, and evaluation settings. \textbf{Average Hits} counts
consecutive successful returns before failure, while \textbf{Average
Error} measures the Euclidean distance between the returned ball's
landing position and its target. We report both fixed-skill evaluation
and adaptive evaluation, in which one policy responds to changing skill
commands during long rallies.

\begin{table}[t]
\centering
\setlength{\tabcolsep}{1.5pt}
\begin{tabular*}{\columnwidth}{@{\extracolsep{\fill}} l c c c c}
\toprule
\textbf{Skill / Repertoire} & \multicolumn{2}{c}{\textbf{PPP MoCap}} & \multicolumn{2}{c}{\textbf{RallyTT}} \\
\cmidrule(lr){2-3} \cmidrule(lr){4-5}
& Hits & Error & Hits & Error \\
\midrule
Forehand Drive       & 6.94 & 0.27 & 8.13  & 0.17 \\
Forehand Slice       & 6.20 & 0.20 & 9.80  & 0.07 \\
Forehand Smash/Flick & 8.80 & 0.39 & 14.13 & 0.22 \\
Backhand Drive       & 5.97 & 0.32 & 6.50  & 0.23 \\
Backhand Slice       & 10.43 & 0.17 & 9.10 & 0.20 \\
\midrule
Shared 5-skill repertoire & 10.93 & 0.26 & 20.84 & 0.17 \\
Full 17-skill repertoire  & --    & --   & 14.11 & 0.19 \\
\bottomrule
\end{tabular*}
\caption{Fixed-skill and adaptive multi-skill performance under the
same PPP pipeline. Dataset, skill count, and evaluation mode are shown
explicitly; errors measure ball-landing distance.}
\label{tab:baseline_comparison}
\end{table}

Table~\ref{tab:baseline_comparison} shows that RallyTT improves return
stability and landing accuracy on four of the five shared skills and
substantially improves adaptive 5-skill performance. It also enables
the full 17-skill benchmark; the lower hit count relative to the
RallyTT 5-skill setting exposes interference within a heterogeneous
repertoire.

\subsection{Effectiveness of the Interaction Prior}

The second experiment evaluates whether RallyTT's paired rally motions contain useful interaction structure. We train CVAE-based interaction priors on two-player RallyTT sequences and evaluate delayed future response prediction. The model receives recent motion history and predicts the controlled player's short-term response after a reaction delay. We measure motion MSE, root position error, joint rotation error, and velocity error using prior-mean predictions.

\begin{table}[t]
\centering
\resizebox{\columnwidth}{!}{
\begin{tabular}{l c c c c c}
\toprule
\textbf{Method} & \textbf{Opponent} & \textbf{MSE} & \textbf{Root Error} & \textbf{Rot Error} & \textbf{Vel Error} \\
\midrule
Self-MLP   & $\times$ & 0.4782 & \textbf{1.0241} & 12.6267 & 0.8463 \\
Both-MLP   & $\surd$  & 0.4561 & 1.0393 & 12.3379 & 0.8201 \\
Self-Attn  & $\times$ & 0.4563 & 1.1256 & 12.4667 & 0.7945 \\
Cross-Attn & $\surd$  & \textbf{0.4202} & 1.1452 & \textbf{12.2644} & \textbf{0.7427} \\
\bottomrule
\end{tabular}}
\caption{Interaction-prior ablation. Opponent cross-attention achieves the lowest MSE, rotation, and velocity errors. Rotation errors are in degrees.}
\label{tab:interaction_ablation}
\end{table}

Table~\ref{tab:interaction_ablation} shows that opponent history helps
future-response prediction and that cross-attention achieves the best
motion MSE, rotation error, and velocity error. Relative to Self-Attn,
Cross-Attn reduces these errors by 7.9\%, 1.6\%, and 6.5\%,
respectively, while root error increases by 1.7\%. This suggests that
opponent motion is more informative for articulated response than for
short-horizon global repositioning, especially without synchronized
ball trajectories.

\begin{table}[t]
\centering
\setlength{\tabcolsep}{2.5pt}
\renewcommand{\arraystretch}{0.9}
\begin{tabular}{l c c c c}
\toprule
\textbf{Test Category} & \textbf{MSE} & \textbf{Root} & \textbf{Rot.} & \textbf{Vel.} \\
\midrule
17 Counter-drive   & 0.4765 & 1.2634 & 14.8316 & 0.7928 \\
18 Counter-smash   & 0.4724 & 1.1950 & 13.7011 & 0.6924 \\
20 Rally w/o ball  & 0.5836 & 1.3107 & 16.4662 & 1.1334 \\
\midrule
Macro Average      & 0.5108 & 1.2563 & 14.9995 & 0.8729 \\
\bottomrule
\end{tabular}
\caption{Zero-shot generalization from category 19 to unseen interaction categories. Rotation errors are in degrees.}
\label{tab:interaction_zero_shot}
\end{table}

We further evaluate cross-category generalization. The
cross-attention CVAE is trained only on category 19 (rally
with ball) and evaluated zero-shot on the unseen interaction
categories 17 (counter-drive), 18 (counter-smash), and 20
(rally without ball). Table~\ref{tab:interaction_zero_shot} reports per-category errors using
the same four metrics. The model obtains reasonable zero-shot
prediction errors on all three unseen categories, indicating
that the paired RallyTT subset contains reusable response
regularities rather than only category specific motion patterns.
Category 20 remains more challenging because it is a ball-free
shadow-rally category, whose timing and response cues differ
from ball-present rallies. These results indicate that the paired RallyTT subset contains useful interaction structure, while also
leaving room for future work on richer ball-state modeling
and causal interaction analysis.

\begin{figure}[t]
\centering
\includegraphics[width=0.92\columnwidth]{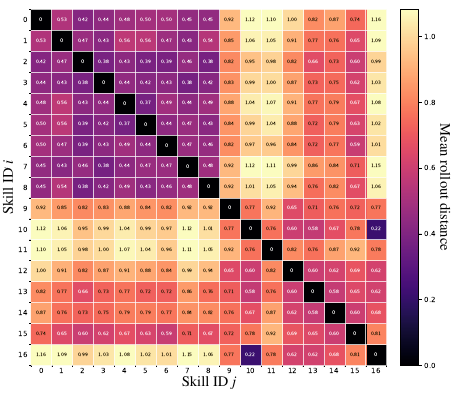}
\caption{Pairwise rollout feature distances among the 17 skill
commands. Most off-diagonal distances are substantially above zero.}
\label{fig:skill_rollout_distance}
\end{figure}

\subsection{Skill Diversity and Collapse Analysis}

To test whether the policy ignores the requested stroke and collapses
to a generic return motion, we run all 17 skill commands under matched
initial state, serve, and target conditions. Let
\(\tau_{i,t}^{(c)}\) be the rollout state of skill \(i\) at time \(t\)
under condition \(c\), and let \(\mathbf{f}\) be a root-relative motion
feature. We compute

\begin{equation}
D_{ij}^{(c)}
=
\frac{1}{T}
\sum_{t=1}^{T}
\left\|
\mathbf{f}(\tau_{i,t}^{(c)})
-
\mathbf{f}(\tau_{j,t}^{(c)})
\right\|_2.
\end{equation}

We average over matched conditions to form the matrix in
Figure~\ref{fig:skill_rollout_distance}; implementation details are in the
supplement. Its mean off-diagonal distance is \(0.7338\), and many pairs
exceed \(1.1\), which is inconsistent with global command collapse.
Skills 10 and 16 are the closest pair
(\(D_{10,16}=0.2159\)), indicating a local near-neighbor relationship
rather than a single shared mode. As complementary evidence, a t-SNE
projection of latent commands sampled during policy rollouts is
provided in the supplemental material. The visualization exhibits
skill-dependent groups with distinct centers in the learned latent
representation. It supports the matched-condition
rollout-distance analysis above. Together, the results show that the
controller remains sensitive to the 17 commands while revealing that
fine-grained neighboring strokes are harder to separate than broad
skill families.

\section{Conclusion}

In this paper, we presented RallyTT, a full-body motion-capture dataset containing 17 isolated stroke skills and four categories of synchronized paired interaction sequences. We established two benchmarks for skill-conditioned humanoid control and opponent-conditioned interaction modeling. Experiments demonstrate stable control across a diverse stroke repertoire and predictive structure in paired rallies, while revealing the difficulty of scaling control to all 17 skills. RallyTT provides a foundation for competitive embodied AI, multi-skill humanoid control, and interaction-aware sports intelligence.

\section*{Acknowledgments}
This work was conducted in part by Ziteng Feng during his appointment as a research assistant at Great Bay University. We thank all the participants. This project was financially supported by the Guangdong Basic and Applied Basic Research Foundation (Grant No. 2025A1515110275) and the Start-up Funding (Grant No. YJKY230078). This work was also supported by the Guangdong Research Team for Communication and Sensing Integrated with Intelligent Computing (Project No. 2024KCXTD047).

\bibliography{aaai2027}

\end{document}